\documentclass[letterpaper]{article} 
\usepackage{aaai2027}  
\usepackage[hyphens]{url}  
\usepackage{graphicx} 
\usepackage{natbib}  
\usepackage{caption} 
\usepackage{amsmath,amssymb}
\usepackage{array}
\usepackage{booktabs}
\usepackage{multirow}

\newcommand{\best}[1]{\textbf{#1}}
\newcommand{\second}[1]{\underline{#1}}

\title{PTLUT-Fuse: Persistent State-Conditioned Lookup Dynamics for Efficient Infrared--Visible Video Fusion}
\author{
    Xilai Li\textsuperscript{\rm 1,2}\equalcontrib,
    Chusheng Fang\textsuperscript{\rm 1}\equalcontrib,
    Yang Liu\textsuperscript{\rm 1},
    Huafeng Li\textsuperscript{\rm 3},
    Haishu Tan\textsuperscript{\rm 1},
    Xiaosong Li\textsuperscript{\rm 1}\corresponding
}
\affiliations{
    \textsuperscript{\rm 1}School of Physics and Optoelectronic Engineering, Foshan University, Foshan, 528225, China.\\
    \textsuperscript{\rm 2}The Hong Kong University of Science and Technology (Guangzhou), Guangzhou, 511453, China.\\
    \textsuperscript{\rm 3}Faculty of Information Engineering and Automation, \mbox{Kunming University of Science and Technology, Kunming, 650500, China.}\\
    20210300236@stu.fosu.edu.cn, 2112555011@stu.fosu.edu.cn, ly25@fosu.edu.cn,\\
    lhfchina99@kust.edu.cn, tanhaishu@fosu.edu.cn, lixiaosong@buaa.edu.cn
}

\begin{document}

\maketitle

\begin{abstract}
Infrared--visible video fusion must preserve thermal target responses and visible structures while allowing the fusion rule to evolve consistently with accumulated video context. Local temporal windows provide recent evidence, but for models without an explicit recurrent state or external memory, observations outside the active window no longer influence the current mapping through a persistent state pathway. A frame-wise lookup table (LUT) queried mainly by current observations has a related limitation: similar current inputs tend to access similar table regions regardless of the preceding video history. We therefore propose PTLUT-Fuse, an efficient framework that assigns different temporal authority to accumulated context and recent changes. A fixed-width spatial state recursively summarizes the processed video prefix and is encoded as a continuous coordinate of the Base Fusion LUT. Together with the current visible luminance and infrared response, this coordinate changes the accessed table entries and interpolation weights before the fused output is formed. Recent aligned deviations are handled separately: they query a Temporal Repair LUT to produce a bounded residual whose spatial amplitude is regulated by TrustGate. Persistent context thus selects the base fusion rule, whereas recent evidence is restricted to corrective influence. PTLUT-Fuse operates strictly causally with a temporal working set that does not grow with the number of processed frames. Experiments on multiple infrared--visible video datasets show that PTLUT-Fuse achieves superior fusion quality and temporal consistency over representative methods while improving downstream task accuracy.
\end{abstract}

\begin{links}
    \link{Code}{https://github.com/ixilai/PTLUT-Fuse}
\end{links}

\section{Introduction}
Infrared and visible sensors provide complementary observations of the same scene~\cite{r27,r28,r29,r38,r39}. Infrared imagery highlights thermal targets under weak or complex illumination, whereas visible imagery preserves richer textures, edges, and background structures. Video fusion, however, requires more than producing a plausible result for each frame~\cite{r13,r30,r16,r40}. The relative contributions of the two modalities and the fusion rule that combines them should evolve coherently with the observed sequence; otherwise, individually reasonable frames may still exhibit flickering thermal responses, unstable contours, or drifting textures when viewed over time.

\begin{figure}[t]
  \centering
   \includegraphics[width=0.95\linewidth]{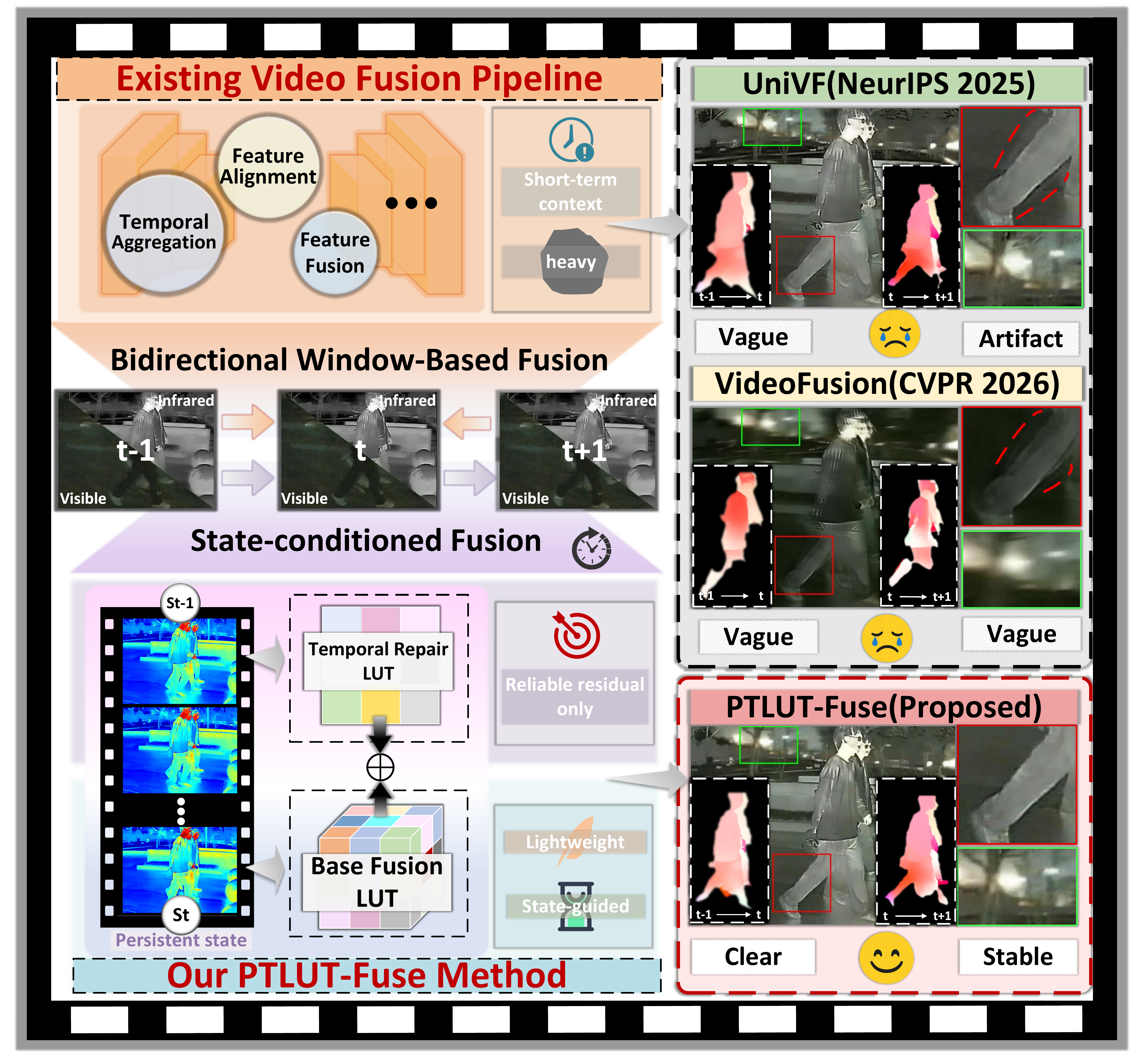}
   \caption{Motivation for persistent state-conditioned lookup.}
   \label{fig1}
\end{figure}

Existing video-fusion methods commonly exploit neighboring-frame interaction, temporal convolution, or finite-window aggregation. These mechanisms effectively capture recent changes, but for models without an explicit recurrent state or external memory, observations cease to affect the current mapping through a persistent pathway once they leave the active window. Enlarging the window extends temporal access, yet increases feature buffering, spatio-temporal interaction, and alignment costs. The first challenge is therefore to retain the influence of an expanding video prefix through a compact state whose temporal storage does not grow with the number of processed frames~\cite{r26}.

Retaining history is not sufficient by itself; the more consequential question is how that history participates in the current fusion decision. LUTs provide an efficient basis for content-dependent mapping because a compact lattice and multilinear interpolation can approximate pixel-wise transformations at low cost. However, a frame-wise LUT queried mainly by current observations cannot explicitly distinguish similar current inputs that occur under different temporal contexts. History is then often introduced after the base result through smoothing or residual correction, rather than being allowed to select the base fusion rule itself. We address this limitation with PTLUT-Fuse (Fig.~\ref{fig1}). The model recursively consolidates preceding context into a fixed-width spatial state and encodes the updated state as a continuous coordinate of the Base Fusion LUT. Together with the current visible luminance and infrared response, this state coordinate changes the lookup position, the accessed table entries, and their interpolation weights. Accumulated context therefore participates in fusion-rule selection before the output is generated.

A persistent state should carry cross-window conditions, but requiring it to also react immediately to every abrupt local variation can blur these two temporal roles. PTLUT-Fuse instead organizes temporal evidence by authority. The persistent state determines the principal mapping through the Base Fusion LUT, while recent aligned deviations can modify that result only through a bounded residual produced by a Temporal Repair LUT. TrustGate acts as a spatial controller of the correction amplitude, regulating how strongly short-term evidence modifies the persistent base result at each spatial location. The two pathways are thus role-separated rather than fully independent: recent deviations are interpreted under the current persistent context while remaining corrective.

The resulting model processes frames in a strictly causal order using only the current observations, the previous persistent state, and a finite recent-feature cache. It requires neither future frames nor a growing history buffer, and its temporal working set remains independent of sequence length. Our main contributions are summarized as follows:
\begin{itemize}
    \item We introduce persistent state-conditioned fusion-rule selection for video fusion. A fixed-capacity spatial state is encoded as a continuous coordinate of the Base Fusion LUT, allowing accumulated context to shape the principal mapping at lookup without expanding table capacity over arbitrary sequence lengths.

    \item We organize temporal evidence into a persistent base mapping and bounded change-responsive repair. Cross-window context selects the main fusion rule, while recent aligned deviations provide only trust-gated residual correction through the Temporal Repair LUT.

    \item We develop a lightweight, strictly causal framework that retains only the previous state and a finite feature cache, keeping temporal storage independent of sequence length with approximately $0.027$M learnable parameters.
\end{itemize}

\section{Related Work}

\subsection{Infrared--Visible Fusion and Temporal Modeling}

Infrared--visible image fusion methods use feature decomposition~\cite{r4}, semantic priors~\cite{r11,r45,liu2025promptfusion}, task feedback~\cite{r17,r18}, and unified representations~\cite{r12,li2026unifusion}. DCEvo~\cite{r17} incorporates discriminative downstream objectives, Every SAM Drop Counts~\cite{r11} introduces semantic guidance, and One Model for ALL~\cite{r12} explores task-agnostic fusion through interactions among low-level vision tasks. RFfusion~\cite{wang2025efficient} enables one-step rectified-flow sampling for efficient image fusion. Text can guide feature fusion through image descriptions~\cite{wang2025multitext} or specify instances to highlight~\cite{wang2025highlight}. These advances improve spatial complementarity and extend fusion beyond visual reconstruction, but image-level models do not explicitly govern how a fusion rule should evolve across a video sequence.
Video fusion methods introduce temporal information through registration, feature propagation, multi-frame aggregation, and memory-enhanced generation. RCVS~\cite{r19} jointly models registration and fusion, while UniVF~\cite{r14} combines optical-flow warping with multi-frame learning. TemCoCo~\cite{r13} introduces visual--semantic and temporal cooperation, VideoFusion~\cite{r15} employs bi-temporal co-attention, and SDMFusion~\cite{r16} integrates a memory-augmented temporal adapter into a one-step diffusion framework for streaming fusion. STAR-VF~\cite{xian2026starvf} combines spatio-temporal representation condensation with flow-free temporal modeling for data-efficient video fusion. These methods use history primarily to align or aggregate representations, or to regulate generated outputs. PTLUT-Fuse instead asks history to select the principal fusion rule: a recurrent state conditions the Base Fusion LUT before output formation, while recent deviations are confined to bounded correction.

\begin{figure*}[t]
  \centering
   \includegraphics[width=0.96\linewidth]{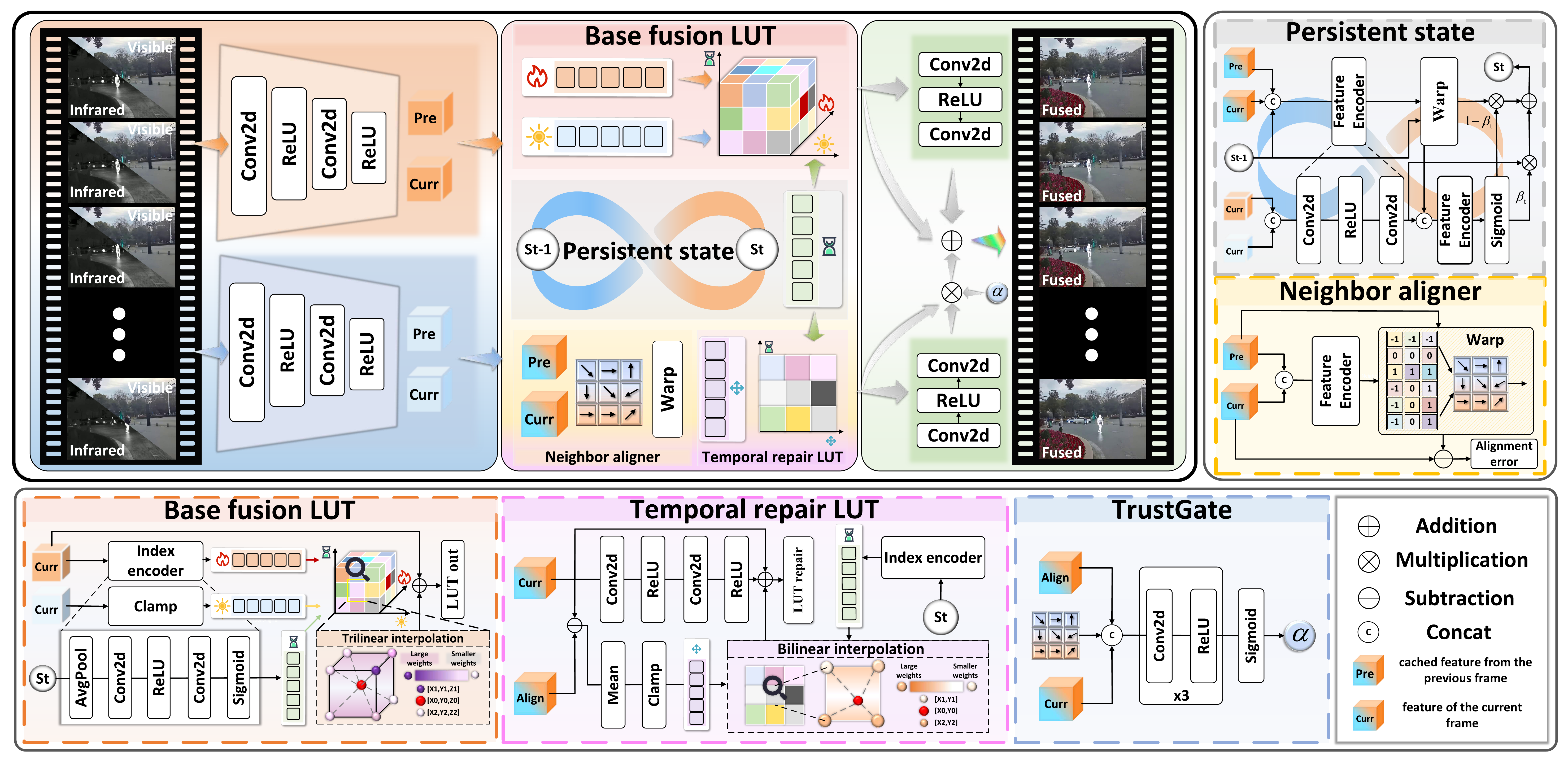}
   \caption{Overall architecture of PTLUT-Fuse with persistent state-conditioned base lookup and trust-gated temporal repair.}
   \label{fig2}
\end{figure*}

\subsection{Conditional Lookup Tables for Efficient Image Processing}

Lookup tables approximate nonlinear image mappings through interpolation over compact lattices, avoiding repeated evaluation of deep image-to-image networks. Learnable 3D LUT methods have evolved from image-adaptive tables for real-time enhancement~\cite{r20,r21} to more efficient and expressive designs based on adaptive intervals~\cite{r22}, separable factorization~\cite{r23}, and higher-dimensional contextual coordinates, such as the context-guided fourth coordinate in SA-LUT~\cite{r24}. However, these conditioning signals are typically derived from the current image or spatial context rather than from recursively accumulated video context.
LUT-Fuse is the closest work to ours, distilling a multi-modal fusion network into learnable LUTs and combining low-order approximation with contextual encoding for efficient infrared--visible image fusion~\cite{r25}. Nevertheless, it remains an image-level formulation without persistent cross-frame state. PTLUT-Fuse extends LUT-based fusion from current-image conditioning to recurrent temporal conditioning by encoding a fixed spatial state as an extra coordinate of the Base Fusion LUT, allowing similar inputs to access different table regions under different contexts. A separate Temporal Repair LUT provides bounded corrections for recent deviations without expanding the base table.

\section{Proposed Method}
\label{sec:method}

\subsection{Problem Formulation and Overview}
\label{sec:overview}

Let $I_t\in[0,1]^{H\times W}$ and $Y_t\in[0,1]^{H\times W}$ denote the infrared frame and visible luminance at time $t$, respectively. For RGB visible inputs, the chrominance channels are retained and recombined with the predicted luminance after fusion; the learnable network operates in the luminance domain. PTLUT-Fuse recursively processes each frame using the previous persistent state $S_{t-1}\in\mathbb{R}^{C_s\times H\times W}$ and a finite feature cache $\mathcal{C}_{t-1}$:
\begin{equation}
    \left(\widehat{Y}_t,S_t,\mathcal{C}_t\right)
    =
    \mathcal{F}_{\theta}
    \left(I_t,Y_t,S_{t-1},\mathcal{C}_{t-1}\right),
    \label{eq:recursive_interface}
\end{equation}
where $\theta$ denotes the learnable parameters. The default configuration uses a $16$-channel state and caches feature pairs from the previous two frames. As shown in Fig.~\ref{fig2}, the model assigns distinct temporal roles to persistent context and recent changes. The persistent state is spatially propagated, integrated with current bimodal evidence, and converted into a coordinate that selects the principal mapping of the Base Fusion LUT. After the base result is formed, recent aligned deviations query a Temporal Repair LUT to produce a bounded residual modulated by TrustGate. Thus, accumulated context determines the base fusion rule, while short-term evidence is limited to corrective influence. Using only the current observations, previous state, and a finite cache, the model supports strictly causal frame-by-frame inference.

\subsection{Current Bimodal Evidence}
\label{sec:encoding}

The lightweight encoders extract modality-specific evidence and form the current state candidate:
\begin{equation}
\begin{aligned}
    F_t^I &= E^I(I_t), \qquad
    F_t^V = E^V(Y_t), \\
    H_t &= E^H\!\left([F_t^I,F_t^V]\right).
\end{aligned}
\label{eq:current_encoding}
\end{equation}
Here, $F_t^I,F_t^V\in\mathbb{R}^{C_f\times H\times W}$ denote the infrared and visible features, and $H_t\in\mathbb{R}^{C_s\times H\times W}$ is the current state candidate. We set $C_f=C_s=16$, and $[\cdot]$ denotes channel-wise concatenation. The joint candidate combines thermal responses and visible structures, defining the current evidence that may enter the recurrent state. The next step determines how this candidate is consolidated with the propagated context.

\subsection{Persistent Context Consolidation}
\label{sec:persistent_state}

The recurrent state should carry preceding context while remaining spatially relevant to the current observations. Directly reusing $S_{t-1}$ at unchanged locations may misplace historical information under scene changes. We therefore predict a local state-propagation field from the previous and current bimodal features:
\begin{equation}
\begin{aligned}
a_t^{s}
&=
A^{s}\!\bigl(
[F_{t-1}^{I},F_{t-1}^{V},F_t^{I},F_t^{V},S_{t-1}]
\bigr),\\
\widetilde{S}_{t-1}
&=
\mathcal{W}\!\left(S_{t-1},a_t^{s}\right),
\end{aligned}
\label{eq:state_propagation}
\end{equation}
where $a_t^{s}\in\mathbb{R}^{2\times H\times W}$ is a learned local sampling field and $\mathcal{W}$ denotes differentiable bilinear sampling. The offsets are bounded using a $\tanh$ activation; they provide local state propagation rather than an explicit optical-flow estimate. A spatial gate then consolidates the propagated context and the current candidate:
\begin{equation}
\begin{aligned}
    \beta_t
    &=
    \sigma\!\left(
    G_{\beta}\!\left(
    \left[
    \widetilde{S}_{t-1},H_t
    \right]
    \right)
    \right), \\
    S_t
    &=
    \left(1-\beta_t\right)
    \odot
    \widetilde{S}_{t-1}
    +
    \beta_t
    \odot
    H_t,
\end{aligned}
\label{eq:state_update}
\end{equation}
where $\sigma$ is the sigmoid function and $\odot$ denotes element-wise multiplication. The gate is predicted at each spatial location and broadcast across state channels. Small values of $\beta_t$ preserve propagated context, whereas large values favor the current candidate. This recursive update maintains a fixed-capacity spatial summary of the processed video prefix. Importantly, the state is not retained as passive context: it is next converted into a lookup coordinate that participates directly in selecting the current fusion rule.

\subsection{Persistent Fusion-Rule Selection}
\label{sec:base_lookup}

The central design of PTLUT-Fuse is to make persistent context part of the rule-selection process itself. Two lightweight index heads convert the consolidated state and current infrared feature into a state coordinate and an infrared coordinate:
\begin{equation}
    s_t^{b}=U^{b}(S_t),
    \qquad
    r_t=U^{I}(F_t^I),
    \label{eq:base_indices}
\end{equation}
where $s_t^{b},r_t\in[0,1]^{1\times H\times W}$. Each index head consists of adaptive pooling, $1\times1$ projection, sigmoid normalization, and bilinear upsampling.

For each pixel $x$, the Base Fusion LUT is queried using
\begin{equation}
    q_t^{b}(x)
    =
    \left[
    Y_t(x),
    s_t^{b}(x),
    r_t(x)
    \right]
    \in[0,1]^3.
    \label{eq:base_query}
\end{equation}
The three coordinates represent current visible luminance, persistent temporal context, and current infrared response. The Base Fusion LUT $\mathcal{T}^{b}$ contains eight nodes along each axis and therefore has $8^3=512$ entries. Its response is obtained through differentiable trilinear interpolation:
\begin{equation}
    Z_t^{b}
    =
    \mathcal{I}_{3}
    \left(
    \mathcal{T}^{b},
    q_t^{b}
    \right),
    \label{eq:base_interpolation}
\end{equation}
where $\mathcal{I}_{3}$ interpolates the $2^3$ neighboring table entries according to query-dependent weights. The interpolated response is refined using the current infrared feature and combined with the visible luminance:
\begin{equation}
\begin{aligned}
    \widehat{Y}_t^{b}
    &=
    \operatorname{clip}\!\Bigl(
    \lambda_v Y_t
    +(1-\lambda_v)
    \tanh\!\bigl(
    Z_t^{b} \\
    &\qquad\qquad
    +\rho^{b}\!\left(
    \left[Z_t^{b},F_t^I\right]
    \right)
    \bigr),
    0,1
    \Bigr),
\end{aligned}
\label{eq:base_output}
\end{equation}
where $\rho^{b}$ is a lightweight refinement block and $\lambda_v=0.35$. Because $s_t^{b}$ is derived from a state that recursively carries preceding context into the current frame, similar observations can access different table regions under different accumulated conditions. The LUT parameters themselves remain fixed during a forward sequence; what changes dynamically are the query coordinates, selected neighboring entries, and interpolation weights. Persistent context therefore changes the principal fusion mapping before output formation rather than merely correcting an already generated frame.

\subsection{Bounded Change-Responsive Repair}
\label{sec:transient_repair}

A consolidated state is well suited to carrying accumulated conditions, but it may respond conservatively to abrupt local changes. PTLUT-Fuse therefore allows recent deviations to refine the persistent base result using a bounded residual whose amplitude is spatially controlled by TrustGate. A Neighbor Aligner first predicts an independent local sampling field from the current and previous bimodal features:
\begin{equation}
\begin{aligned}
    a_t^{n}
    &=
    A^{n}\!\left(
    [F_{t-1}^{I},F_{t-1}^{V},F_t^{I},F_t^{V}]
    \right), \\
    \widetilde{F}_{t-1}^{m}
    &=
    \mathcal{W}\!\left(F_{t-1}^{m},a_t^{n}\right),
    \qquad m\in\{I,V\}.
\end{aligned}
\label{eq:neighbor_alignment}
\end{equation}
The learned field supports local feature comparison and is not interpreted as an explicit motion estimate. Recent deviation is measured from the aligned previous frame and the second-previous cached frame:
\begin{equation}
\begin{aligned}
    \overline{\Delta}_t^{m}
    &=
    \eta_1
    \left(F_t^{m}-\widetilde{F}_{t-1}^{m}\right)
    +
    \eta_2
    \left(F_t^{m}-F_{t-2}^{m}\right), \\
    d_t
    &=
    \operatorname{clip}\!\left(
    \frac{1}{2}\operatorname{mean}_{c}
    \left(
    |\overline{\Delta}_t^{I}|
    +
    |\overline{\Delta}_t^{V}|
    \right),0,1\right),
\end{aligned}
\label{eq:temporal_difference}
\end{equation}
where $\eta_1=0.6$ and $\eta_2=0.4$. When the second-previous features are unavailable, only the first difference is used. The deviation coordinate is interpreted together with a state-derived repair coordinate:
\begin{equation}
\begin{aligned}
    s_t^{r} &= U^{r}(S_t), \\
    q_t^{r}(x)
    &=
    [d_t(x),s_t^{r}(x)]
    \in[0,1]^2, \\
    Z_t^{r}
    &=
    \mathcal{I}_{2}
    \left(\mathcal{T}^{r},q_t^{r}\right).
\end{aligned}
\label{eq:repair_lookup}
\end{equation}
The Temporal Repair LUT \(\mathcal{T}^{r}\) contains \(8^2=64\) entries, with \(\mathcal{I}_{2}\) denoting bilinear interpolation over four neighbors. The coordinates \(s_t^r\) and \(d_t\) couple the repair to persistent context and recent local changes, respectively. TrustGate serves as a spatial controller of residual amplitude. It uses alignment discrepancy and sampling magnitude as matching cues:
\begin{equation}
\begin{aligned}
    e_t
    &=
    \frac{1}{2}
    \left(
    \|\widetilde{F}_{t-1}^{I}-F_t^{I}\|_{1,c}
    +
    \|\widetilde{F}_{t-1}^{V}-F_t^{V}\|_{1,c}
    \right), \\
    m_t
    &=
    \operatorname{mean}_{c}\!\left(|a_t^{n}|\right).
\end{aligned}
\label{eq:trust_cues}
\end{equation}

The spatial repair weight is predicted as
\begin{equation}
\begin{aligned}
    \alpha_t
    &=
    \alpha_{\min}
    +
    (\alpha_{\max}-\alpha_{\min})
    \sigma\!\Bigl(
    G_{\alpha}\!\bigl(\bigl[
    F_t^{I},F_t^{V}, \\
    &\qquad\qquad
    \tanh(e_t/\tau_e),
    \tanh(m_t/\tau_m)
    \bigr]\bigr)
    \Bigr).
\end{aligned}
\label{eq:trust_gate}
\end{equation}
Here, $\|\cdot\|_{1,c}$ denotes the channel-wise mean absolute difference, with
$\alpha_{\min}=0.02$, $\alpha_{\max}=0.75$, $\tau_e=5$, and $\tau_m=3$. Let $\overline{\Delta}_t=
[\overline{\Delta}_t^{I},\overline{\Delta}_t^{V}]$. The gated repair residual and final output are
\begin{equation}
\begin{aligned}
    R_t
    &=
    \lambda_r\alpha_t\odot
    \tanh\!\Bigl(
    Z_t^{r} \\
    &\qquad
    +
    \rho^{r}\!\bigl(\bigl[
    Z_t^{r},
    E_{\Delta}(\overline{\Delta}_t),
    F_t^{I},
    F_t^{V}
    \bigr]\bigr)
    \Bigr), \\
    \widehat{Y}_t
    &=
    \operatorname{clip}\!\left(
    \widehat{Y}_t^{b}+R_t,
    0,1
    \right),
\end{aligned}
\label{eq:repair_and_output}
\end{equation}
where $E_{\Delta}$ and $\rho^{r}$ denote the difference encoder and lightweight repair block, respectively, and $\lambda_r=0.8$. The Temporal Repair LUT does not generate an alternative fused image; it supplies a bounded correction to the persistent base result. The range of $\alpha_t$, the factor $\lambda_r$, and the $\tanh$ nonlinearity jointly bound the amplitude of the residual added to the persistent base result.

\begin{figure*}[t]
  \centering
   \includegraphics[width=0.97\linewidth]{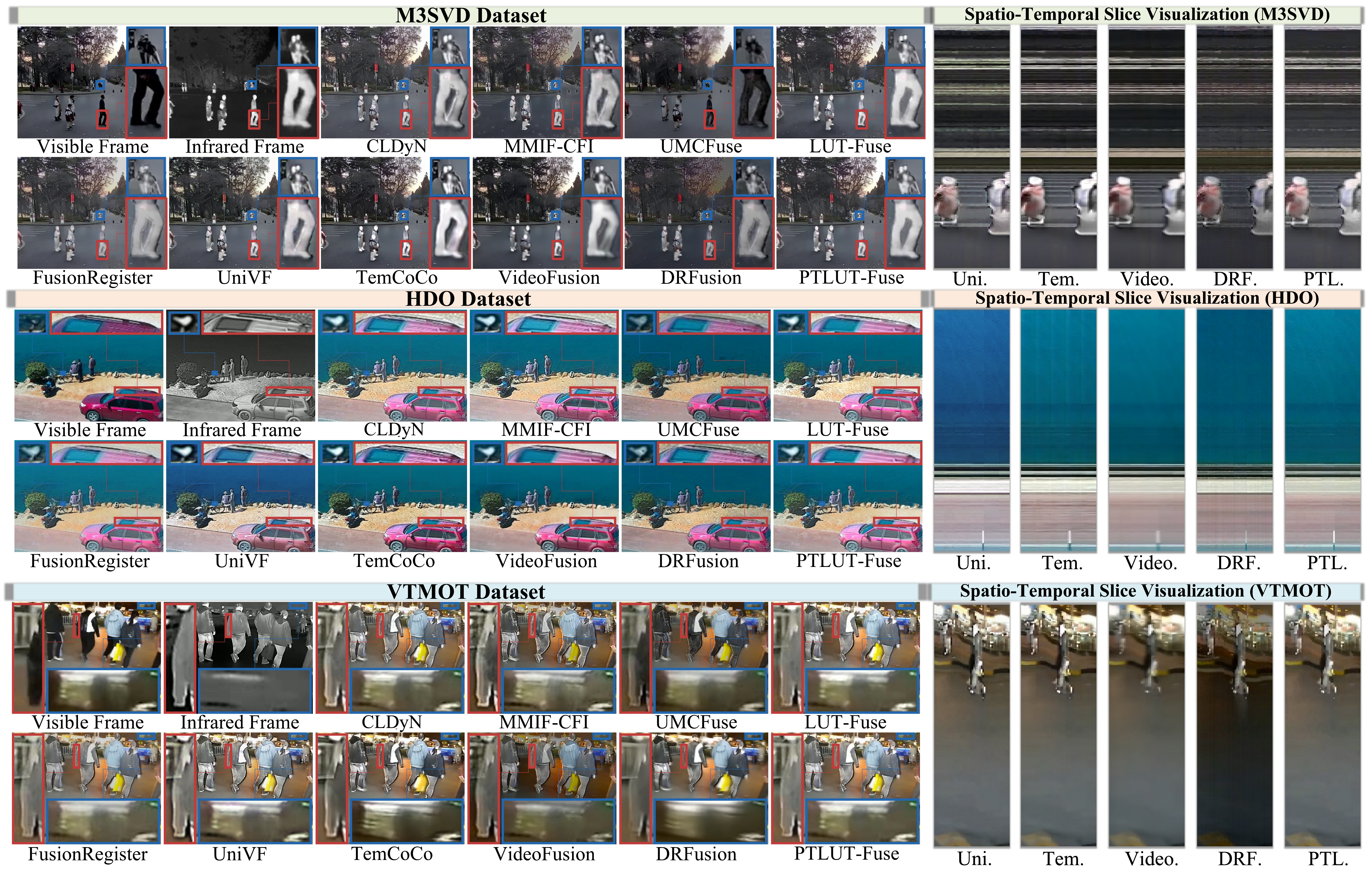}
\caption{Representative fusion results on M3SVD, HDO, and VTMOT.
The close-up views facilitate inspection of target prominence and local
texture recovery, whereas the final column exposes frame-to-frame
fluctuations through corresponding spatio-temporal slices.}
   \label{fig3}
\end{figure*}

\begin{table*}[t]
\centering
\fontsize{9}{9.5}\selectfont
\setlength{\tabcolsep}{0pt}
\newcommand{\tabTE}{$Q_{\mathrm{TE}}\!\mathord{\uparrow}$}
\newcommand{\tabNCIE}{\kern-1.2pt$Q_{\mathrm{NCIE}}\!\mathord{\uparrow}$\kern1.2pt}
\newcommand{\tabMMCI}{\kern-0.9pt MMCI$\!\downarrow$\kern0.9pt}
\begin{tabular*}{\textwidth}{@{\extracolsep{\fill}}l
    @{\hspace{2.2pt}}w{r}{35pt}@{\hspace{2.6pt}}
    *{3}{w{c}{26.7pt}}w{c}{27.1pt}w{c}{27.1pt}@{\hspace{1.7pt}}
    *{3}{w{c}{26.7pt}}w{c}{27.1pt}w{c}{27.1pt}@{\hspace{1.7pt}}
    *{3}{w{c}{26.7pt}}w{c}{27.1pt}w{c}{27.1pt}@{}}
\toprule
\multirow{2}{*}{Method} & \multirow{2}{*}{Pub.} &
\multicolumn{5}{c}{\textbf{M3SVD}} &
\multicolumn{5}{c}{\textbf{HDO}} &
\multicolumn{5}{c}{\textbf{VTMOT}} \\
\cmidrule(lr){3-7}\cmidrule(lr){8-12}\cmidrule(lr){13-17}
 &  & MI$\uparrow$ & VIF$\uparrow$ & SSIM$\uparrow$ & \tabTE & \tabNCIE & MI$\uparrow$ & VIF$\uparrow$ & SSIM$\uparrow$ & \tabTE & \tabNCIE & MI$\uparrow$ & VIF$\uparrow$ & SSIM$\uparrow$ & \tabTE & \tabNCIE \\
\midrule
VideoFusion & CVPR~26 & 3.9356 & 0.5875 & 0.3527 & 0.3903 & 0.8120 & 3.1042 & 0.5244 & 0.3535 & 0.3553 & 0.8074 & 3.1587 & 0.5342 & 0.2756 & 0.4319 & 0.8082 \\
DRFusion & ICML~26 & 2.6004 & 0.4791 & 0.3866 & 0.3754 & 0.8060 & 2.9691 & 0.6044 & 0.4883 & 0.3552 & 0.8079 & 2.9020 & 0.6702 & 0.4030 & 0.4089 & 0.8071 \\
UniVF & NeurIPS~25 & 4.5712 & \second{0.7934} & \second{0.4590} & 0.4221 & \second{0.8167} & 3.6582 & \second{0.7517} & \best{0.5131} & 0.3716 & 0.8111 & 4.0147 & \second{0.8865} & \second{0.4678} & 0.4324 & \second{0.8126} \\
TemCoCo & ICCV~25 & 3.8259 & 0.5907 & 0.3832 & 0.3742 & 0.8121 & 2.6978 & 0.5178 & 0.3780 & 0.3374 & 0.8062 & 3.0082 & 0.5867 & 0.3387 & 0.4408 & 0.8078 \\
\midrule
FusionRegister & CVPR~26 & 3.9927 & 0.6816 & 0.4444 & \second{0.4695} & 0.8127 & 3.0523 & 0.5797 & 0.4395 & \second{0.4355} & 0.8076 & 3.2775 & 0.6941 & 0.3792 & \second{0.4711} & 0.8084 \\
CLDyN & CVPR~26 & 4.2444 & 0.7806 & 0.4373 & 0.4335 & 0.8146 & 3.1938 & 0.7173 & 0.4812 & 0.3789 & 0.8084 & 3.3683 & 0.8042 & 0.4353 & 0.4339 & 0.8095 \\
MMIF-CFI & CVPR~26 & 2.5673 & 0.5228 & 0.4124 & 0.3673 & 0.8062 & 2.1540 & 0.5672 & 0.4693 & 0.3444 & 0.8046 & 2.3652 & 0.6555 & 0.4018 & 0.4018 & 0.8053 \\
UMCFuse & TIP~25 & 3.2010 & 0.4948 & 0.3018 & 0.3909 & 0.8087 & 2.7434 & 0.4581 & 0.3356 & 0.3514 & 0.8068 & 3.3012 & 0.5616 & 0.2974 & 0.4153 & 0.8092 \\
LUT-Fuse & ICCV~25 & \second{4.7767} & 0.7140 & 0.4280 & 0.4572 & 0.8162 & \second{4.2851} & 0.6896 & 0.4752 & 0.4310 & \second{0.8137} & \second{4.1200} & 0.7727 & 0.4219 & 0.4563 & 0.8125 \\
\midrule
\textbf{PTLUT-Fuse} & -- & \best{6.2482} & \best{0.8498} & \best{0.4791} & \best{0.4719} & \best{0.8306} & \best{5.0370} & \best{0.7985} & \second{0.5037} & \best{0.4482} & \best{0.8181} & \best{5.4035} & \best{0.8891} & \best{0.4715} & \best{0.4835} & \best{0.8213} \\
\midrule
Method & Pub. & $Q_{\mathrm{MI}}\!\uparrow$ & $Q_{\mathrm{P}}\!\uparrow$ & $Q_{\mathrm{M}}\!\uparrow$ & \tabMMCI & MS2R$\!\downarrow$ & $Q_{\mathrm{MI}}\!\uparrow$ & $Q_{\mathrm{P}}\!\uparrow$ & $Q_{\mathrm{M}}\!\uparrow$ & \tabMMCI & MS2R$\!\downarrow$ & $Q_{\mathrm{MI}}\!\uparrow$ & $Q_{\mathrm{P}}\!\uparrow$ & $Q_{\mathrm{M}}\!\uparrow$ & \tabMMCI & MS2R$\!\downarrow$ \\
\midrule
VideoFusion & CVPR~26 & 0.5557 & 0.4513 & 0.3028 & 0.1566 & 0.1652 & 0.4463 & 0.3051 & 0.3227 & 0.1745 & 0.2284 & 0.4700 & 0.2183 & 0.2772 & 0.3238 & 0.8122 \\
DRFusion & ICML~26 & 0.3945 & 0.3632 & 0.2447 & 0.2000 & 0.1346 & 0.4302 & 0.4135 & 0.3916 & 0.2406 & 0.1916 & 0.4534 & 0.3482 & 0.3444 & 0.2502 & 0.5618 \\
UniVF & NeurIPS~25 & 0.6430 & \best{0.5887} & \second{0.6030} & \second{0.0882} & 0.1266 & 0.5171 & 0.4872 & \second{0.7168} & \best{0.0974} & \second{0.1803} & 0.5919 & \best{0.4622} & \best{0.8113} & \second{0.1818} & \best{0.5045} \\
TemCoCo & ICCV~25 & 0.5389 & 0.4905 & 0.2452 & 0.1652 & 0.1500 & 0.3872 & 0.2961 & 0.2893 & 0.1724 & 0.2146 & 0.4464 & 0.2482 & 0.2834 & 0.2689 & 0.7092 \\
\midrule
FusionRegister & CVPR~26 & 0.5694 & 0.5123 & 0.3888 & 0.1046 & \second{0.1262} & 0.4375 & 0.3393 & 0.3236 & 0.1352 & 0.1896 & 0.4906 & 0.3135 & 0.3198 & 0.2369 & 0.5724 \\
CLDyN & CVPR~26 & 0.6017 & \second{0.5856} & 0.5117 & 0.1018 & \second{0.1262} & 0.4576 & \best{0.5067} & 0.6058 & 0.1140 & 0.1816 & 0.5021 & 0.4564 & 0.5866 & 0.2255 & 0.5531 \\
MMIF-CFI & CVPR~26 & 0.3701 & 0.4291 & 0.3055 & 0.1470 & 0.1332 & 0.3085 & 0.3877 & 0.3769 & 0.1680 & 0.1811 & 0.3545 & 0.3557 & 0.3834 & 0.2914 & 0.5365 \\
UMCFuse & TIP~25 & 0.4615 & 0.4234 & 0.2367 & 0.1228 & 0.1360 & 0.3973 & 0.2984 & 0.3101 & 0.1800 & 0.2168 & 0.4899 & 0.2717 & 0.3055 & 0.2102 & 0.6038 \\
LUT-Fuse & ICCV~25 & \second{0.6778} & 0.4820 & 0.4853 & 0.1044 & 0.1274 & \second{0.6103} & 0.4172 & 0.4877 & 0.0990 & 0.1807 & \second{0.6214} & 0.3606 & 0.4780 & 0.1958 & 0.5686 \\
\midrule
\textbf{PTLUT-Fuse} & -- & \best{0.8813} & 0.5596 & \best{0.9622} & \best{0.0843} & \best{0.1261} & \best{0.7155} & \second{0.4884} & \best{0.7273} & \second{0.0988} & \best{0.1774} & \best{0.8066} & \second{0.4577} & \second{0.7347} & \best{0.1765} & \second{0.5309} \\
\bottomrule
\end{tabular*}

\caption{Quantitative comparison on M3SVD, HDO, and VTMOT. Best and second-best results are bolded and underlined, respectively. All metrics favor higher values except MMCI and MS2R. Video baselines precede image baselines.}
\label{tab1}
\end{table*}

\subsection{Learning and Causal Streaming}
\label{sec:optimization}

All components are jointly optimized through differentiable LUT interpolation. 
Given the infrared and visible source references \(I_t^{\star}\) and 
\(Y_t^{\star}\), we adopt a standard fusion objective that combines intensity 
preservation, source consistency, gradient retention, and structural similarity:
\begin{equation}
    \mathcal{L}_{\mathrm{fusion}}
    =
    \mathcal{L}_{\max}
    +
    \mathcal{L}_{\mathrm{cons}}
    +
    \mathcal{L}_{\mathrm{grad}}
    +
    \mathcal{L}_{\mathrm{ssim}}.
    \label{eq:fusion_loss}
\end{equation}
Specifically, \(\mathcal{L}_{\max}\) preserves salient source intensities, 
\(\mathcal{L}_{\mathrm{cons}}\) encourages source information retention, and 
\(\mathcal{L}_{\mathrm{grad}}\) and \(\mathcal{L}_{\mathrm{ssim}}\) maintain local 
structures. We further regularize the temporal evolution of the fused sequence and recurrent 
state:
\begin{equation}
\begin{aligned}
    \mathcal{L}_{\mathrm{temp}}
    &=
    \frac{1}{T-1}
    \sum_{t=2}^{T}
    \left\|
    \omega_t\odot
    \left(
    \widehat{Y}_t-\widehat{Y}_{t-1}
    \right)
    \right\|_1, \\
    \mathcal{L}_{\mathrm{state}}
    &=
    \frac{1}{T-1}
    \sum_{t=2}^{T}
    \left\|
    S_t-S_{t-1}
    \right\|_1,
\end{aligned}
\label{eq:temporal_state_losses}
\end{equation}
where
\(\omega_t=\exp\!\left(-|\widehat{Y}_t-\widehat{Y}_{t-1}|/\tau_y\right)\)
and \(\tau_y=0.1\). The adaptive weight relaxes output regularization around 
substantial temporal changes, while \(\mathcal{L}_{\mathrm{state}}\) suppresses 
abrupt state variations. Together, they promote coherent temporal evolution 
without introducing a separate temporal inference mechanism. The complete 
objective is
\begin{equation}
    \mathcal{L}
    =
    \mathcal{L}_{\mathrm{fusion}}
    +
    0.5\mathcal{L}_{\mathrm{temp}}
    +
    0.04\mathcal{L}_{\mathrm{state}}.
    \label{eq:total_loss}
\end{equation}
At inference, PTLUT-Fuse uses the same causal pipeline. We set
\(S_0=\mathbf{0}\) and disable transient repair for the first frame;
thereafter, only the current state and two latest bimodal feature pairs are
kept. Storage is independent of sequence length, while per-frame cost
depends on resolution and fixed model settings.

\section{Experiments}

\subsection{Experimental Settings}
\label{sec:experimental_settings}

\paragraph{Datasets.}
Training uses 44 registered sequences (28,794 aligned frame pairs) from
M3SVD~\cite{r15}, HDO~\cite{r19}, and VTMOT~\cite{r31}; evaluation uses
their test splits.

\begin{table}[!t]
\centering
\footnotesize
\setlength{\tabcolsep}{0pt}
\begin{tabular*}{\columnwidth}{@{\extracolsep{\fill}}lccccc@{}}
\toprule
Method
& MI$\!\uparrow$
& VIF$\!\uparrow$
& SSIM$\!\uparrow$
& $Q_{\mathrm{TE}}\!\uparrow$
& $Q_{\mathrm{P}}\!\uparrow$ \\
\midrule
w/o LUT
& \second{5.3707}
& 0.8311
& 0.4799
& \second{0.4612}
& 0.4950 \\
w/o Persistent State
& 5.0584
& 0.8296
& \second{0.4812}
& 0.4504
& \best{0.5021} \\
w/o Temporal Repair
& 4.8734
& 0.7702
& 0.4751
& 0.4504
& 0.4681 \\
w/o Temporal Loss
& 5.0650
& 0.8303
& 0.4807
& 0.4512
& 0.5010 \\
w/o State Loss
& 5.1983
& \second{0.8354}
& 0.4797
& 0.4551
& 0.4993 \\
\addlinespace[2pt]
\textbf{PTLUT-Fuse (Full)}
& \best{5.5629}
& \best{0.8458}
& \best{0.4848}
& \best{0.4679}
& \second{0.5019} \\
\midrule
Method
& $Q_{\mathrm{MI}}\!\uparrow$
& $Q_{\mathrm{NCIE}}\!\uparrow$
& $Q_{\mathrm{M}}\!\uparrow$
& MMCI$\!\downarrow$
& MS2R$\!\downarrow$ \\
\midrule
w/o LUT
& \second{0.7747}
& \second{0.8215}
& 0.7803
& 0.1432
& \second{0.2833} \\
w/o Persistent State
& 0.7307
& 0.8192
& 0.7641
& 0.1396
& 0.2844 \\
w/o Temporal Repair
& 0.7013
& 0.8196
& \second{0.8017}
& \best{0.1175}
& 0.2834 \\
w/o Temporal Loss
& 0.7315
& 0.8192
& 0.7799
& 0.1396
& 0.2843 \\
w/o State Loss
& 0.7500
& 0.8201
& 0.7877
& 0.1339
& 0.2839 \\
\addlinespace[2pt]
\textbf{PTLUT-Fuse (Full)}
& \best{0.8011}
& \best{0.8233}
& \best{0.8081}
& \second{0.1199}
& \best{0.2781} \\
\bottomrule
\end{tabular*}

\caption{Mean ablation results across M3SVD, HDO, and VTMOT (best in bold, second-best underlined).}
\label{tab:ablation_mean}
\end{table}

\paragraph{Training Details.}
Seven-frame clips use joint \(256\times256\) cropping with synchronous
random flipping and rotation. We train from scratch with Adam for
30 epochs (54,000 iterations), batch size 16, and learning rate
\(1\times10^{-4}\) (decayed to \(5\times10^{-5}\) at 30,000 iterations)
in PyTorch 2.11.0 (BasicSR 1.3.3.10) on one NVIDIA A800 (80\,GB).

\paragraph{Evaluation Metrics.}
Frame-level metrics are MI, VIF, SSIM, \(Q_{\mathrm{TE}}\),
\(Q_{\mathrm{P}}\), \(Q_{\mathrm{MI}}\), \(Q_{\mathrm{NCIE}}\), and
\(Q_{\mathrm{M}}\)~\cite{r32}; temporal metrics are MMCI and
MS2R~\cite{r33,r14}. SSIM averages source similarities.

\paragraph{Compared Methods.}
We compare with VideoFusion~\cite{r15}, DRFusion~\cite{r34}, UniVF~\cite{r14}, TemCoCo~\cite{r13}, FusionRegister~\cite{r35}, CLDyN~\cite{r18}, MMIF-CFI~\cite{r36}, UMCFuse~\cite{r37}, and LUT-Fuse~\cite{r25}. All methods use the same test sequences and input resolutions. Image-based baselines fuse each infrared and visible frame pair independently.

\begin{figure}[!t]
    \centering
    \includegraphics[width=0.98\columnwidth]{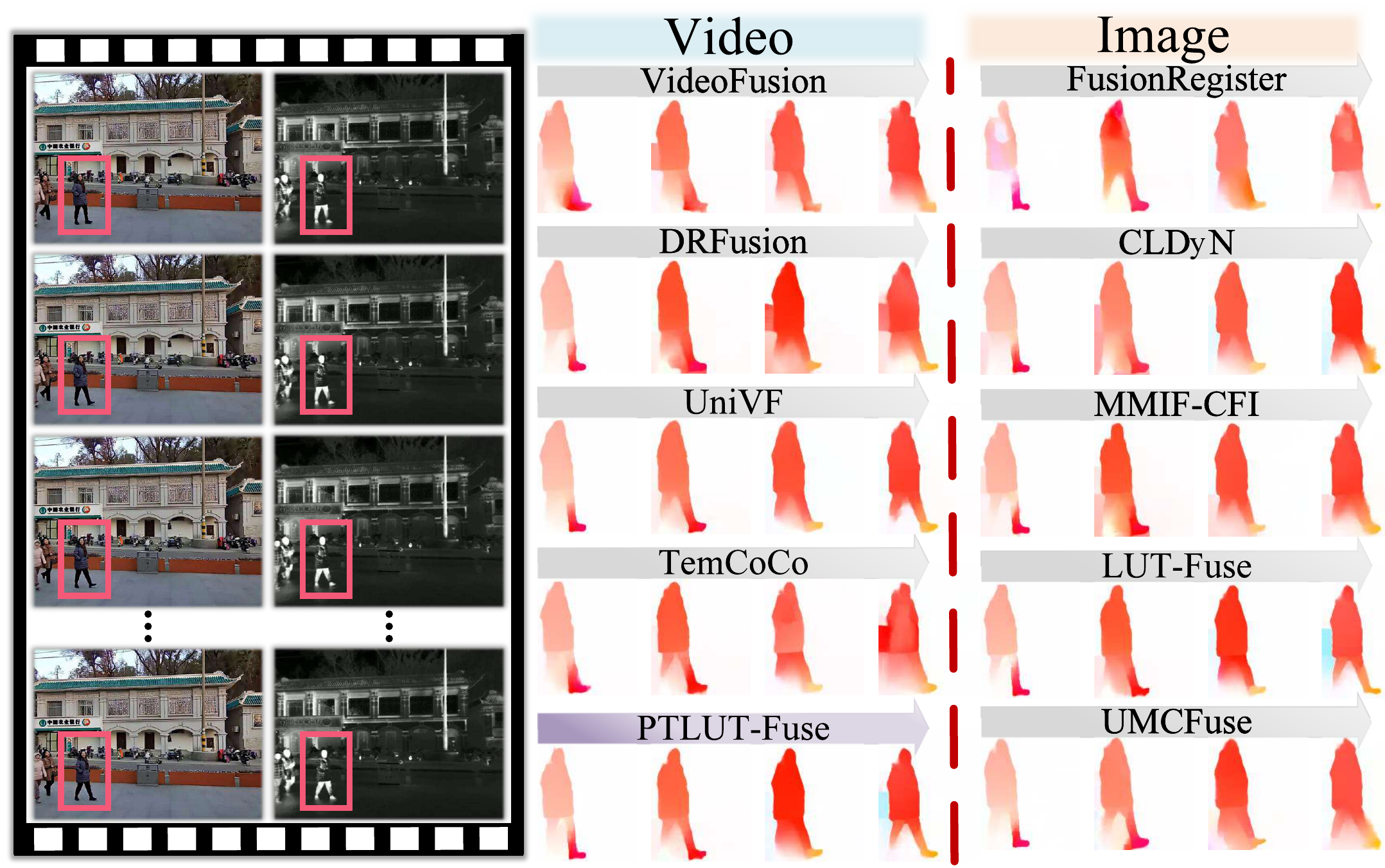}
    \caption{Optical-flow visualization of the highlighted pedestrian region.
    Source frames are shown on the left; video and image fusion methods
    are grouped on the right.}
    \label{fig:flow_visual}
\end{figure}

\begin{table}[t]
\centering
    \fontsize{9}{9.5}\selectfont
    \setlength{\tabcolsep}{0pt}
    \newcommand{\efficiencyrowstrut}{%
        \rule[\dimexpr-\dp\strutbox*142/100\relax]{0pt}%
        {\dimexpr(\ht\strutbox+\dp\strutbox)*142/100\relax}}
    \begin{tabular*}{\linewidth}{@{\extracolsep{\fill}}>{\efficiencyrowstrut}l
        *{3}{@{\hspace{1.3pt}}r}@{}}
    \toprule
    Method
    & \multicolumn{1}{c}{\makebox[31pt][c]{Params (M)$\!\downarrow$}}
    & \multicolumn{1}{c}{GFLOPs/frame$\!\downarrow$}
    & \multicolumn{1}{c}{FPS$\!\uparrow$} \\
    \midrule
    VideoFusion & 6.751 & 549.008\,/\,1647.023 & 7.217\,/\,2.426 \\
    DRFusion & 112.690 & 13197.593\,/\,13197.593 & 1.152\,/\,1.142 \\
    UniVF & 9.158 & 1507.479\,/\,4897.859 & 4.547\,/\,1.584 \\
    TemCoCo & 19.213 & 917.244\,/\,2754.953 & 10.916\,/\,3.607 \\
    \midrule
    \textbf{PTLUT-Fuse} & \best{0.027} & \best{13.898\,/\,41.695} & \best{224.819\,/\,76.508} \\
    \bottomrule
    \end{tabular*}
    \caption{Video fusion efficiency at $640{\times}480$ / $1280{\times}720$.
    DRFusion uses its default $256{\times}256$ internally.}
    \label{tab:computational_efficiency}
\end{table}

\begin{figure}[t]
    \centering
    \includegraphics[width=0.96\columnwidth]{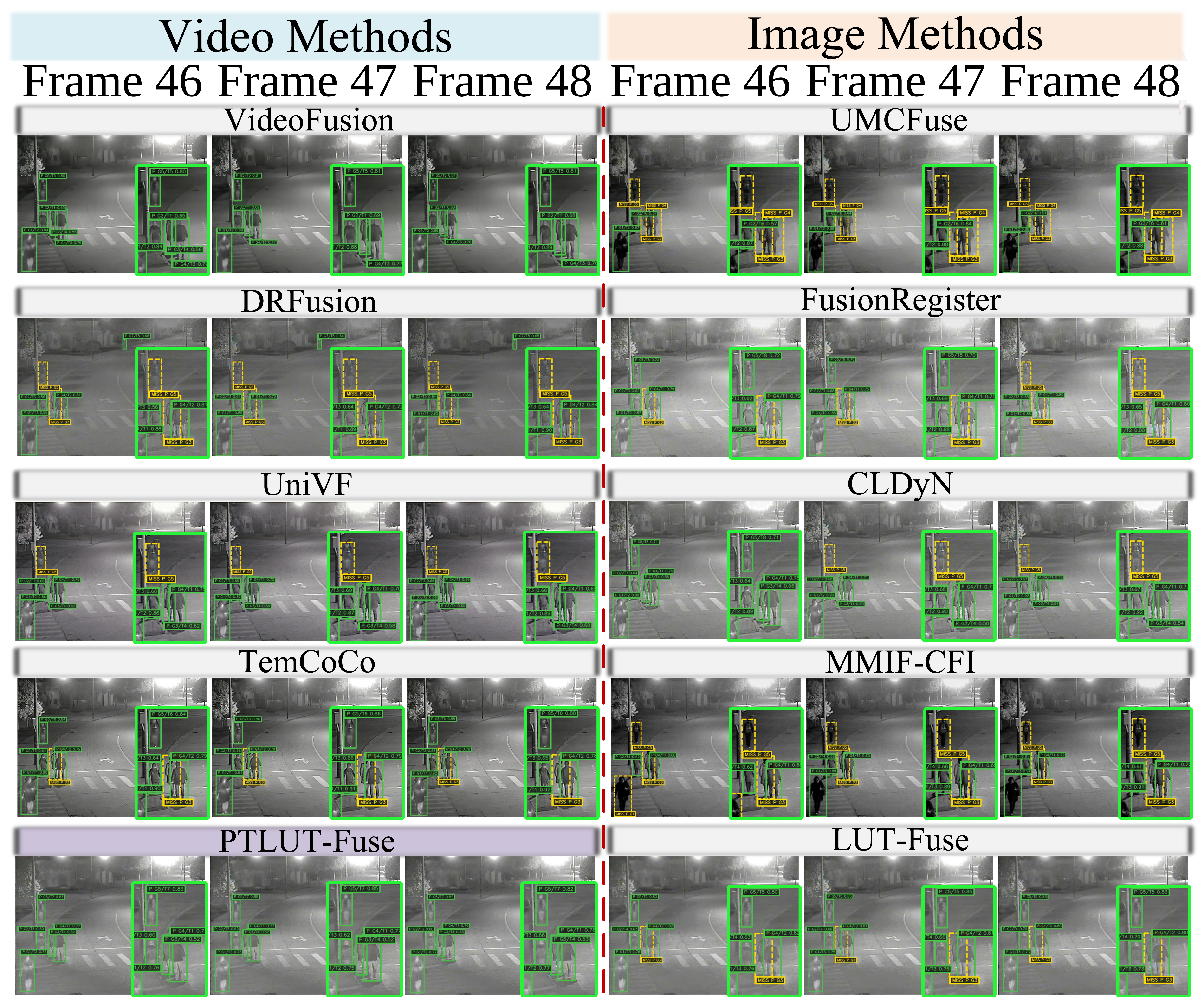}
    \caption{VTMOT tracking (RGBT234-11, frames~46--48).
    Solid green and dashed yellow boxes mark matches and misses.
    Labels show GT/track IDs and IoU.}
    \label{fig:tracking_visual}
\end{figure}

\begin{table}[t]
\centering
\fontsize{9}{9.5}\selectfont
\setlength{\tabcolsep}{0pt}
\begin{tabular*}{\linewidth}{@{\extracolsep{\fill}}l@{\hspace{1.3pt}}
    *{5}{w{c}{26.35pt}}w{c}{25.1pt}w{c}{26.6pt}@{}}
\toprule
\multicolumn{8}{@{}l@{}}{\makebox[\linewidth][l]{%
    \rlap{Method}\hphantom{FusionRegister}\hfill
    HOTA$\!\uparrow$\hfill DetA$\!\uparrow$\hfill AssA$\!\uparrow$\hfill
    MOTA$\!\uparrow$\hfill MOTP$\!\uparrow$\hfill IDSW$\!\downarrow$\hfill
    IDF1$\!\uparrow$}} \\
\midrule
VideoFusion
& 34.091
& 19.587
& 60.977
& 18.144
& \best{70.447}
& \second{10}
& \second{37.792} \\
DRFusion
& 33.470
& 20.698
& 55.885
& 16.271
& 69.200
& 15
& 36.624 \\
UniVF
& 30.803
& 18.340
& 53.331
& 13.813
& 68.854
& 11
& 33.619 \\
TemCoCo
& 29.997
& 17.765
& 52.183
& 16.087
& 70.162
& 14
& 33.576 \\
UMCFuse
& 27.984
& 14.186
& 58.519
& 8.829
& 68.846
& 11
& 26.295 \\
FusionRegister
& 33.131
& 19.983
& 56.889
& \second{20.502}
& 69.338
& \second{10}
& 37.635 \\
CLDyN
& 32.902
& 20.287
& 54.834
& 17.926
& 69.200
& 12
& 37.362 \\
MMIF-CFI
& 30.071
& 17.692
& 52.522
& 17.726
& 68.104
& 13
& 34.339 \\
LUT-Fuse
& \second{35.246}
& \second{21.158}
& \second{61.736}
& 17.274
& \second{70.175}
& 16
& 37.608 \\
\midrule
\textbf{PTLUT-Fuse}
& \best{36.141}
& \best{21.543}
& \best{62.656}
& \best{21.070}
& 70.062
& \best{8}
& \best{40.620} \\
\bottomrule
\end{tabular*}

\caption{Downstream object tracking results on VTMOT (best in bold, second-best underlined; lower is better for IDSW).}
\label{tab:tracking}
\end{table}

\subsection{Qualitative Comparison}

Figure~\ref{fig3} illustrates the balance between thermal saliency and
visible detail. Compared methods weaken targets, wash out textures, or
soften moving edges, whereas PTLUT-Fuse preserves sharp pedestrians
(M3SVD, VTMOT), roof and wall textures (HDO), and crisp spatio-temporal
motion traces. Figure~\ref{fig:flow_visual} compares pedestrian optical flow.

\subsection{Quantitative Comparison}
\label{sec:quantitative_comparison}

In Table~\ref{tab1}, PTLUT-Fuse ranks first in 23 of 30 dataset--metric
cases and within the top two in 29. It leads MI, VIF, $Q_{\mathrm{TE}}$,
$Q_{\mathrm{MI}}$, and $Q_{\mathrm{NCIE}}$ on all three datasets,
with the lowest MMCI on M3SVD/VTMOT and lowest MS2R on M3SVD/HDO.

\subsection{Ablation Study}
\label{sec:ablation}

Table~\ref{tab:ablation_mean} averages the five ablations over M3SVD, HDO,
and VTMOT. Full ranks first on eight metrics and second on two.

\paragraph{Base Fusion LUT.}
Removing the LUT weakens content-adaptive nonlinear mapping between
current modalities and temporal context, lowering MI, VIF, and
$Q_{\mathrm{MI}}$ while raising MMCI, confirming its role in frame
integration and temporal mapping consistency.

\paragraph{Persistent State.}
Without persistent state, the Base Fusion LUT lacks prior context; MI
and $Q_{\mathrm{MI}}$ drop while MMCI rises by 16.4\%, confirming its
necessity for coherent cross-frame rule selection.

\paragraph{Temporal Repair LUT.}
Removing temporal repair reduces MI by 12.4\% and lowers VIF and
$Q_{\mathrm{MI}}$. While the persistent state stabilizes the base rule,
the repair LUT uses recent deviations to recover abrupt motion and
shifting boundaries under TrustGate amplitude control.

\paragraph{Temporal Loss.}
Removing the temporal loss leaves the architecture unchanged but drops
output-evolution supervision, making the model more frame-oriented with
lower MI and $Q_{\mathrm{MI}}$ and higher MMCI.

\paragraph{State Loss.}
The state loss prevents recurrent state drift across frames; removing it
alters selected LUT entries and weights, lowers MI and $Q_{\mathrm{MI}}$,
and increases MMCI, confirming its complementarity to output-level
temporal supervision.

\subsection{Computational Efficiency}

At 480p (Table~\ref{tab:computational_efficiency}), PTLUT-Fuse uses
0.027M parameters and 13.898 GFLOPs/frame at 224.819 FPS. Relative to
the video baselines, parameters and FLOPs are $250.0$--$4173.7\times$
and $39.5$--$949.6\times$ lower, with $20.6$--$195.2\times$ higher throughput.

\subsection{Downstream Multi-Object Tracking}
\label{sec:tracking}

VTMOT tracking uses identical detector, weights, inference settings, and
ByteTrack configuration~\cite{r44}. PTLUT-Fuse leads six of seven
metrics in Table~\ref{tab:tracking} (HOTA~\cite{r42}, DetA, AssA, MOTA,
IDF1, IDSW), strengthening detection and identity consistency. In
Figure~\ref{fig:tracking_visual}, it tracks pedestrian G3 as T4 across
all three frames where compared baselines miss it.

\section{Conclusion}

We presented PTLUT-Fuse, a lightweight causal framework extending
lookup-table fusion from current-frame conditioning to persistent
state-conditioned rule selection. A fixed-capacity spatial state
summarizes past context and conditions the Base Fusion LUT so
accumulated evidence shapes the principal mapping before output
formation. Recent aligned deviations query a Temporal Repair LUT with
TrustGate-bounded amplitude for controlled local correction while
keeping temporal memory independent of sequence length. Benchmarks on
M3SVD, HDO, and VTMOT, plus ablation and tracking evaluations, confirm
strong fusion quality, temporal consistency, and efficiency.

\section*{Acknowledgments}
This research was supported by the Key Field Special Project of the Guangdong Provincial Department of Education (No. 2026ZDZX2002), the Natural Science Foundation of Guangdong Province (No. 2024A1515011880), the Basic and Applied Basic Research Foundation of Guangdong Province (No. 2023A1515140077), and the Research Fund of Guangdong-Hong Kong-Macao Joint Laboratory for Intelligent Micro-Nano Optoelectronic Technology (No. 2020B1212030010).

\bibliography{aaai2027}

\end{document}